\documentclass[10pt,twocolumn,letterpaper]{article}

\usepackage[pagenumbers]{cvpr} %

\usepackage{amsthm,amsmath}

\usepackage{graphicx}
\graphicspath{{figures/}}
\usepackage{subcaption}

\usepackage{booktabs}
\usepackage{multirow}

\definecolor{cvprblue}{rgb}{0.21,0.49,0.74}
\usepackage[pagebackref,breaklinks,colorlinks,allcolors=cvprblue]{hyperref}

\def\confName{}
\def\confYear{}

\title{DUET: A Dual Horizon Pipeline for Uncertainty-Aware Tumor Segmentation}

\author{
Harshit Kalra$^{1}$$^{\dagger}$ \quad
Parvathy S. Nath$^{2,3}$ \quad
Saurabh R. Nagar$^{4}$ \quad
Washim Saahil$^{4,5}$ \\
Sandip P. Trivedi$^{6}$ \quad
Shravan Hanasoge$^{1}$ \quad
Nilmani Mathur$^{6}$ \quad
Rajdeep Sensarma$^{6}$ \\
Swapnil Rane$^{2,3,4,7}$ \quad
Piyush Srivastava$^{8}$$^{\ddagger}$ \quad
Tripti Bameta$^{3,4}$$^{\S}$ \\[2mm]
{\small $^{1}$Department of Astronomy and Astrophysics, Tata Institute of Fundamental Research, Mumbai, India} \\
{\small $^{2}$Department of Pathology, Tata Memorial Hospital, Mumbai, India} \\
{\small $^{3}$Homi Bhabha National Institute, Mumbai, India} \\
{\small $^{4}$Department of Digital and Computational Oncology, Advanced Centre for Treatment, Research and} \\
{\small Education in Cancer (ACTREC), Navi Mumbai, India} \\
{\small $^{5}$Indian Institute of Technology Bombay, Mumbai, India} \\
{\small $^{6}$Department of Theoretical Physics, Tata Institute of Fundamental Research, Mumbai, India} \\
{\small $^{7}$Department of Surgical Pathology, ACTREC, Navi Mumbai, India} \\
{\small $^{8}$School of Technology and Computer Science, Tata Institute of Fundamental Research, Mumbai, India} \\[1mm]
{\footnotesize $^{\dagger}$\texttt{harshitkalra13@gmail.com} \quad $^{\ddagger}$\texttt{piyush.srivastava@tifr.res.in} \quad $^{\S}$\texttt{tbameta@actrec.gov.in}}
}

\begin{document}

\maketitle
\begin{abstract}
Reliable tumor segmentation in digital pathology demands not only high pixel-wise accuracy on target tissue, but also rigorous detection of out-of-distribution (OOD) failure modes. We present DUET, a framework that flags two distinct failure modes of a deployed segmentation model from its own encoder embeddings. We evaluate DUET on annotated whole-slide images of oral squamous cell carcinoma (OSCC) and assess its generalization across multiple previously unseen cohorts using three encoders: an ImageNet-pretrained ResNet34, a general-purpose foundation model DINOv2 ViT-L, and the pathology foundation model UNI2-h.
Even with foundation-model encoders, segmentation performance degrades under unmodeled biological shifts and on rare morphologies underrepresented in the training data. To address this, we distinguish OOD inputs, that range from stain and scanner shifts to different tumor morphologies and different organs, from in-distribution errors on rare morphologies of the same cancer type, and propose a complementary two-branch detector. First, we characterize the training distribution in the segmentation encoder's embedding space with a Gaussian Mixture Model (GMM) and score each patch by its negative log-likelihood (NLL) under it, outperforming an MC-dropout uncertainty baseline across encoders. Second, since rare morphological variants lie within the training distribution yet induce localized segmentation failure, we learn to predict per-patch false-positive and false-negative fractions directly from the same embeddings. Across an ImageNet-pretrained ResNet34, a general-purpose DINOv2 ViT-L and the domain specific UNI2-h, we observe that the gain from domain-specific pretraining is far more pronounced in OOD detection than in segmentation accuracy itself. Together, our segmentation model and the two detectors form a pipeline that segments tumor, while also indicating when its output should not be trusted. Our work thus serves as a step toward uncertainty-aware computational pathology.
\end{abstract} %
\section{Introduction}
\label{sec:intro}
Confirming a diagnosis for cancers still relies on a pathologist examining a tissue biopsy under the microscope. With advances in imaging technology and the adoption of whole-slide imaging, tissue slides can now be captured digitally and examined on a screen. The growing volume of digitised slides has opened the door to applying artificial intelligence (AI) in pathology~\cite{niazi}, which could help reduce the burden on pathologists~\cite{vander}.

Deep learning models have reached high accuracy in segmenting tumor regions on curated benchmarks. Bringing them into routine clinical use, however, remains difficult, for three main reasons. First, before clinical use, the accuracy of a model must be demonstrated on large and varied data. Second, a model with accuracy comparable or even superior to a human may also face variation in real-world data that cannot be fully anticipated, such as different scanners, staining procedures that vary from batch to batch, and tumor morphologies that continue to evolve. A new whole slide image (WSI) may therefore differ substantially from the data seen during training, and in such cases the model can fail silently, sometimes even with highly confident predictions. Identifying such inputs is formally known as out-of-distribution (OOD) detection. Third, even when a model reaches good accuracy on both training and test data, some very rare morphologies of the same cancer type may be too underrepresented for the model to learn them. Errors on such cases are known as in-distribution errors.

To study these three problems, we chose tumor segmentation in oral squamous cell carcinoma (OSCC) as our setting. Oral cancer is the most common cancer among men in India and the second most common overall after breast cancer~\cite{globocan2024india}, driven largely by tobacco use and alcohol consumption. Many patients are diagnosed late, with more than half presenting at an advanced stage (TNM stage III or IV), and more than 96\% of cases are squamous cell carcinomas~\cite{tmc_oc}. As the number of oral cancer cases grows~\cite{francis2026}, the number of slides to be examined also increases, adding to the already heavy workload of pathologists in India~\cite{desai}. We therefore build a segmentation pipeline for OSCC that not only segments tumor but also flags where its output should not be trusted. This paper makes the following contributions:
\begin{itemize}
  \item We train tumor-epithelium segmentation models for oral squamous cell carcinoma with three encoders, an ImageNet-pretrained ResNet34, a general-purpose DINOv2 ViT-L and the histopathology foundation model UNI2-h, on an Indian cohort~\cite{ocat,N0} and show that they generalize to multiple external cohorts from different populations, scanners and staining protocols, including TCGA HNSC~\cite{tcga}, ORCA~\cite{orca} and OCDC~\cite{ocdc}.
  \item We show that using a domain-specific self-supervised foundation model (UNI2-h) as the encoder improves OOD detection far more than it improves segmentation accuracy, compared to a general-purpose self-supervised vision model (DINOv2 ViT-L) and a fully trained CNN baseline (ImageNet-pretrained ResNet34). Further, we show that the features of the domain-specific encoder separate the different kinds of OOD data from each other and from the training data, a property that does not emerge for the other two encoders.
  \item We propose a framework that addresses two distinct failure modes of a deployed segmentation model: in-distribution errors on rare morphologies and out-of-distribution inputs. We estimate false-negative and false-positive fractions per patch from the segmentation encoder's own embeddings and aggregate them to slide-level recall and precision estimates. For OOD detection, we score patches by their negative log-likelihood under a GMM fitted to the training patch features, and show that this outperforms a Monte Carlo dropout (MC-dropout) uncertainty baseline across encoders.
\end{itemize}

\section{Related Work}
\label{sec:related_work}
Our work touches three lines of research, tumor segmentation in histopathology, out-of-distribution detection, and detection of segmentation errors on in-distribution data. Semantic segmentation assigns a label to every pixel of an image. For our task, this means outlining tumor epithelium directly on the slide, pixel by pixel. Several works have addressed tumor segmentation in oral cancer, but each has limitations. \citet{orca} introduced the ORCA dataset and compared multiple segmentation architectures on it, yet their best model reached an IoU of only 56\% on tumor pixels and was tested only on the small ORCA test split. \citet{ocdcgrp} reported a Dice score of 92\% on OCDC~\cite{ocdc} dataset, but the model was trained and evaluated on a held-out split of the same dataset, lacking external cohort validation. \citet{ocunet} also evaluated their framework on test data drawn from the same source as the training data. None of these studies test their models on multiple external cohorts, so their generalizability remains unverified.

Beyond segmentation accuracy, a deployed model must also be able to recognize
 and flag inputs it was not trained for.
Abstractly, an image is just an $H \times W \times 3$ array, but it is hard to directly
use these pixel values to understand the characteristics of the image that
would be of relevance to a pathology task.
Therefore, we extract image features from the image with the help of the
model, and seek to understand the training distribution as defined over these
extracted features.
 Existing methods differ in which features they use and how they turn them into
 an OOD score.
 Uncertainty-based methods obtain several predictions for the same input, for
 example with MC-dropout~\cite{mcd} or test-time augmentation~\cite{tta},
 average them and compute a pixel-wise entropy map from the averaged prediction.
 To turn the pixel-wise entropy map into a single OOD score, some use its mean
 entropy directly~\cite{pixelagguncertainity}.
 Another approach is to compute several statistics of the map, fit a Gaussian
 mixture model (GMM) on them and use the negative log-likelihood (NLL) under the
 GMM as an OOD score~\cite{spatialaware2026}.
 Encoder-based methods instead take features from the bottleneck of the encoder
 and model their distribution with a single Gaussian, using the Mahalanobis
 distance as the score~\cite{lunglesion}.
 Our method follows the encoder-based approach.
 We take features from the encoder bottleneck, reduce their dimensionality with
 PCA, and replace the single Gaussian with a Gaussian mixture model to represent
 the training distribution. Such a density model is only as informative as the feature space it is fit to, and the quality of similar feature space has been studied for histopathology foundation models. The UNI paper~\cite{uni} compares the quality of UNI's representations against other histopathology foundation models and against a ViT-L transferred from a supervised pan-cancer classification task. The comparison uses \(k\)-nearest neighbors~\cite{knn} to test whether patches of the same class lie close together in feature space. The authors also evaluate UNI on several segmentation tasks, where it
 performs best or comparably to the best model in all cases. \citet{BS26} showed
 that general histopathology foundation models such as UNI2-h outperform
 organ-specific foundation models as well as ResNets and ViTs trained from
 scratch. However, these studies have limitations.
 \citet{BS26} cover only classification and not segmentation.
 Neither study compares general vision foundation models with general
 histopathology foundation models, and both report only task accuracy, giving no
 insight into OOD detection.

Detecting whether an input is far from the training distribution is
   only one aspect of uncertainty awareness.
 Even on data from its own training distribution, a model can produce wrong
 segmentations. %
   Such errors can arise due to various underlying reasons. %
 For example, within a single cancer type such as squamous cell carcinoma, there are several
 subtypes that may differ in morphology.
 The training data may not represent all of them sufficiently, so the model may
 fail to learn the underrepresented ones.
 One potential method targeting this problem takes the features of a frozen
 model after training and passes them to a second deep neural network that
 predicts the loss of each patch~\cite{HighsensitivityPancancerAI2026}.
 At inference, both networks are run together, and a higher predicted loss
 indicates a less reliable model output.
 We split this problem further into separately predicting false negatives and
 false positives, since the two call for different actions when such errors are
 found.
\section{Methodology}
\label{sec:method}

\begin{figure*}[t]
  \centering
  \includegraphics[width=0.75\textwidth]{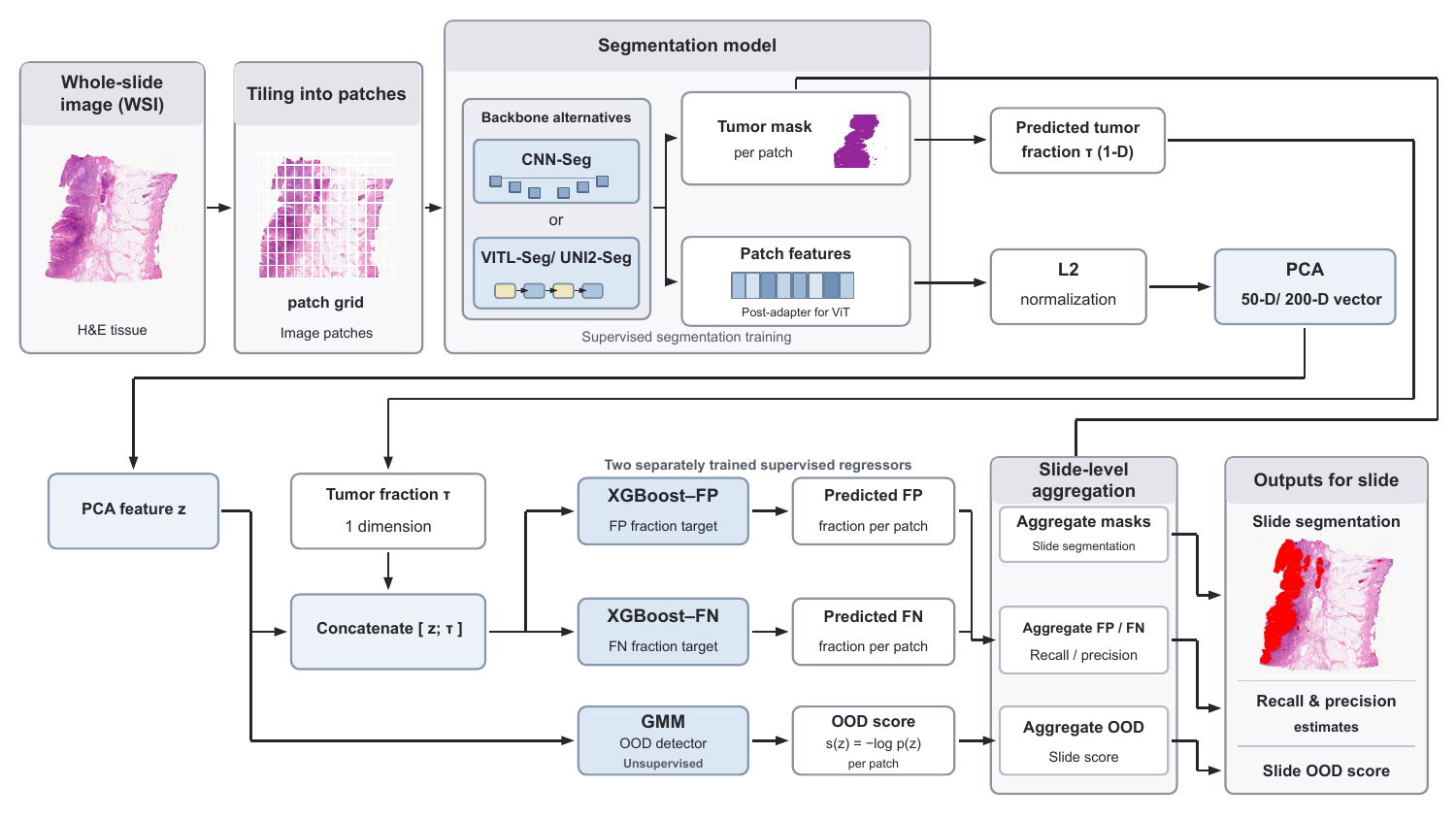}
\caption{\textbf{DUET segments tumors and flags two distinct failure modes.}
The segmentation model produces a tumor mask and an encoder embedding for each patch of a whole-slide image.
A Gaussian mixture model scores how atypical each patch is, while two XGBoost regressors combine PCA features with the predicted tumor fraction to estimate false-positive and false-negative fractions, including on rare in-distribution morphologies.
Patch outputs are aggregated into a slide-level tumor map, precision and recall estimates, and an out-of-distribution score.}
  \label{fig:pipeline}
\end{figure*}

\paragraph{Problem Setup and Overview}
Figure~\ref{fig:pipeline} gives an overview of our pipeline. A WSI is tiled into patches of $P \times P$ pixels, with $P = 256$ at a resolution of 1 micron per pixel (mpp). Each patch is passed through the segmentation model, which outputs a tumor-epithelium mask together with the image features used by the two detectors: Section~\ref{sec:seg-models} describes the different segmentation models we evaluate. The OOD detector, described in more detail in Section~\ref{sec:ood}, then assigns the patch a score that measures how far it lies from the training data. The in-distribution error detector, described in Section~\ref{sec:in-distribution}, takes the image features concatenated with the predicted tumor fraction and estimates the fraction of false-negative and false-positive pixels in the patch. For every patch, the system thus outputs a segmentation mask together with these two reliability signals. All patch-level outputs can finally be aggregated to the WSI level, as also described in Sections~\ref{sec:ood} and~\ref{sec:in-distribution}.

We now set up some notation and terminology for discussing the above components.
Let $x \in \mathbb{R}^{P \times P \times 3}$ denote the RGB image of a patch and $z = F(x, g)$ the normalised and dimensionality-reduced patch feature vector extracted from a segmentation model $g$. Let $\mathcal{D}_{\mathrm{train}}$ denote the set of all training patches, and $\mathcal{Z}_{\mathrm{train}} = \{\, F(x, g) : x \in \mathcal{D}_{\mathrm{train}} \,\}$ the set of feature vectors of all training patches. We articulate the definition of OOD in our setting through domain knowledge. Our models are trained on oral squamous cell carcinoma slides, so a new slide can be OOD in three ways. First, it may differ in staining procedure and scanner but not in tissue or tumor morphology, for example a slide of the same cancer from a different hospital. Second, it may show the same tissue but a different tumor morphology, for example a different cancer type in the same organ. Third, it may differ in both tissue and tumor morphology, for example a cancer from another part of the body. 

Aside from the above OOD modes, within $\mathcal{D}_{\mathrm{train}}$ there may be patches on which the model silently produces a wrong segmentation. Consider a patch $x$ drawn from the training distribution. We define \emph{in-distribution error detection} as the task of estimating the fraction of false-negative and false-positive pixels in its predicted mask, using the patch features $F(x, g)$ concatenated with the predicted tumor fraction $\tau$.

\subsection{Segmentation Models}
\label{sec:seg-models}
This subsection introduces the three segmentation models used in the rest of this study, CNN-Seg, ViTL-Seg and UNI2H-Seg.

\noindent\textbf{CNN-Seg} combines an ImageNet-pretrained
ResNet34~\cite{resnet} encoder with a randomly initialised U-Net-style decoder~\cite{unet}.
The encoder extracts feature maps at five resolutions: 1/2, 1/4, 1/8, 1/16 and
1/32 of the input size, with the 1/32 map
(whose dimensions are $8 \times 8 \times 512$)
serving as the bottleneck.
The decoder correspondingly has five blocks.
In each block, the incoming feature map is upsampled by a $2 \times 2$ transposed
convolution and concatenated channel-wise with the encoder feature map of the
same resolution via a skip connection.
The concatenated features then pass through two $3 \times 3$ same convolutions with
one-pixel zero-padding, each followed by batch normalization and ReLU.
In the final block, the upsampled feature map is concatenated with the input
image instead, and an additional $1 \times 1$ convolution after the two
$3 \times 3$ convolutions maps the channels to per-pixel class scores.

\smallskip\noindent\textbf{UNI2H-Seg} 
combines the UNI2-h histopathology foundation model~\cite{uni} as the encoder and a ViT-Adapter~\cite{vitadapter} to extract spatial features, with a randomly initialised U-Net-style decoder with the same block design as CNN-Seg. The ViT-Adapter uses a CNN-based spatial prior module to extract feature maps at 1/4, 1/8, 1/16 and 1/32 of the input resolution.
After every six transformer blocks of UNI2-h, an injector adds these spatial features to the generated tokens while an extractor updates the spatial features from the same generated tokens, both using deformable attention~\cite{deformattn}.
The ViT-Adapter then combines the generated tokens with its 1/16 feature map, which for our $256 \times 256$ patches is a $16 \times 16$ grid. Since UNI2-h generates one token per $14 \times 14$-pixel region, we resize the input to UNI2-h from $256 \times 256$ to $224 \times 224$ using bilinear interpolation, so that it also yields a $16 \times 16$ token grid. In the decoder, the 1/32 map serves as the bottleneck, the 1/16, 1/8 and 1/4 maps are passed via skip connections, and the input image is concatenated in the final block. As the adapter produces no 1/2 feature map, the corresponding decoder block has no skip connection. A more detailed explanation and diagram of the architecture is given in 
Section~\ref{sec:supp_vit_adapter} of 
the supplementary material.

\smallskip\noindent\textbf{ViTL-Seg} ViTL-Seg is identical to UNI2H-Seg except for the encoder, which is replaced by a general-purpose DINOv2-pretrained ViT-L~\cite{dinov2}. Everything else, including the ViT-Adapter, the placement of injectors and extractors, the input resizing and the decoder, is kept the same.

\smallskip\noindent\textbf{Patch Stitching} All three segmentation models process one patch at a time, whereas segmentation quality is assessed at the WSI level.  This requires the patch predictions to be assembled into a slide-level mask. Simply predicting on non-overlapping patches and concatenating the outputs produces boundary artifacts. We instead follow an approach of \citet{patchstitching}: patches are extracted with overlap,
and the overlapping predictions are blended with per-pixel weights that decrease linearly toward each patch border, normalised so that the weights sum to one at every pixel.

\subsection{Out-of-distribution detector}
\label{sec:ood}
We instantiate the patch feature $F(x, g)$ described above as the output of the final encoder layer of the trained segmentation model. For CNN-Seg, we apply global average pooling to the $8 \times 8 \times 512$ bottleneck feature map, giving a 512-dimensional vector. For ViTL-Seg and UNI2H-Seg, we use the CLS token from the final layer of the respective encoder, which is 1024-dimensional for DINOv2 ViT-L and 1536-dimensional for UNI2-h. The CLS token is a learned token prepended to the patch tokens that attends to all of them and is trained to summarize the whole image, which is why it is the standard global representation for ViTs~\cite{vit}. Since the ViT-Adapter injects spatial features into the patch tokens before each group of transformer blocks, this CLS token reflects the adapter interactions and differs from that of the standalone UNI2-h or ViT-L.
Each feature vector is L2-normalised and projected to a lower dimension with PCA fitted on the training set. We then model the training distribution by fitting a GMM on $\mathcal{Z}_{\mathrm{train}}$, the features of all training patches. We used eight GMM components to represent the diversity of patches expected in WSIs. These components are expected to capture a range of tissue types and morphologies, including epithelium, muscle, immune-rich stroma, cartilage-rich stroma, fat, and tumor, as well as artifacts and boundary patches, and the choice of eight thus reflects the patch categories we aimed to represent. For a patch with features $z = F(x, g)$, the score $s(z)$ is the negative log-likelihood (NLL) of $z$ under this GMM. A higher score indicates that the patch is less probable under the training distribution.

We compare our method with the MC-dropout based uncertainty approach of
\citet{spatialaware2026}.
In their approach, for every patch, the segmentation mask is predicted 10 times with dropout kept
active at test time.
The 10 outputs are averaged and the per-pixel entropy of the averaged prediction
gives a $P \times P$ entropy map.
From this map, 16 statistics are computed. These include the global average entropy, the patch-level maximum average, above-threshold and above-quantile averages, the balanced class average and imbalanced class average, the quantile foreground ratio, and three spatial measures of how the uncertainty is distributed within the patch. Their exact definitions and parameters are given in Section~\ref{sec:supp_mcd_feats} of the supplementary material.
A GMM is fitted on these 16-dimensional vectors of all training patches, and
each patch is scored by its NLL under this GMM, in the same way as for our
features.

To aggregate the scores obtained for both methods at the WSI level, we compute the mean and the mode of the patch scores in a WSI, $s^{\mathrm{WSI}}_{\mathrm{mean}}$ and $s^{\mathrm{WSI}}_{\mathrm{mode}}$, and the fraction of patches whose score exceeds the 95th percentile of the training patch scores, $s^{\mathrm{WSI}}_{\mathrm{frac}}$. We report $s^{\mathrm{WSI}}_{\mathrm{mean}}$ in the main paper and compare the other two aggregations in Tables~\ref{tab:supp_wsi_mode} and~\ref{tab:supp_wsi_frac} of the supplementary material.

\smallskip\noindent\textbf{Evaluation Metrics} We evaluate OOD detection at both patch and WSI level. At patch level, we compute the 95th percentile $p_{95}$ of the scores of all training patches and flag a new patch with features $z$ as OOD if its score $s(z) > p_{95}$. For each method, we report the percentage of patches in each OOD dataset that are flagged, which we denote $\mathrm{TPR}@\mathrm{FPR}_{5}$. In other words, it is the fraction of OOD patches that are flagged when the threshold is set so that 5\% of the training patches are flagged. At WSI level, we proceed analogously with the slide-level score $s^{\mathrm{WSI}}_{\mathrm{mean}}$. We compute its 95th percentile $p^{\mathrm{WSI}}_{95}$ over all training slides and flag a slide as OOD if $s^{\mathrm{WSI}}_{\mathrm{mean}} > p^{\mathrm{WSI}}_{95}$. The percentage of flagged slides in each OOD dataset is then $\mathrm{TPR}@\mathrm{FPR}_{5}$ at slide level.

\subsection{In-distribution error detector}
\label{sec:in-distribution}
Errors in tumor segmentation can be classified into two types: false positives (FP, over-segmentation), where non-tumor tissue is labeled as tumor, and false negatives (FN, under-segmentation), where tumor is missed. %
These errors have different clinical consequences. A missed tumor region can delay diagnosis and treatment, whereas a falsely marked region typically leads to additional review. Our approach distinguishes between the two error types, estimating both FN and FP for every patch and aggregating these estimates to the WSI level precision and recall. This gives a measure of segmentation quality for slides that have passed the OOD check.

We use the same patch features as in Section~\ref{sec:ood}, i.e.\ the 512-d CNN-Seg bottleneck vector, the 1024-d CLS token of ViTL-Seg and the 1536-d CLS token of UNI2H-Seg, all L2-normalised and projected with PCA fitted on the training set. To the PCA-projected patch feature $z \in \mathbb{R}^{d}$ we append the predicted tumor fraction $\tau$, i.e.\ the fraction of pixels predicted as tumor by the segmentation model. The resulting vector
  \(v = [\, z \,;\, \tau \,] \in \mathbb{R}^{d+1}\)
is the input to the regressors, where $[\,\cdot\,;\,\cdot\,]$ denotes concatenation. This is motivated by the fact that $\tau$ bounds both error fractions $f_{\mathrm{FN}}$ and $f_{\mathrm{FP}}$, defined in the next paragraph. False positives can only occur among pixels predicted as tumor, and false negatives only among pixels predicted as non-tumor, so that $f_{\mathrm{FP}} \leq \tau$ and $f_{\mathrm{FN}} \leq 1 - \tau$. The tumor fraction thus bounds the possible error, while the patch features carry the morphological information needed to locate the actual error within this bound. To verify that the error detector does not rely mainly on $\tau$, we perform an ablation with and without the predicted tumor fraction, reported in Section~\ref{sec:supp_tau_ablation} of 
the supplementary material.

Separate XGBoost~\cite{xgb} regressors are trained on these features to predict the FN and
FP fractions of each patch, which are defined as
  \(
  f_{\mathrm{FN}} = \frac{\mathrm{FN}}{P^2},  %
  f_{\mathrm{FP}} = \frac{\mathrm{FP}}{P^2},
  \)
  \label{eq:fractions}
where $\mathrm{FN}$ and $\mathrm{FP}$ are the numbers of false-negative and false-positive pixels, and $P$ is the patch size. At inference, each patch is processed in the same way as during training. The patch embedding is extracted from the encoder, L2-normalised, projected with the fitted PCA, and concatenated with the predicted tumor fraction $\tau$. The XGBoost regressors then predict the FN and FP fractions $\hat{f}_{\mathrm{FN}}$ and $\hat{f}_{\mathrm{FP}}$ for that patch. These are converted to predicted pixel counts,
\begin{equation}
  \widehat{\mathrm{FN}} = \hat{f}_{\mathrm{FN}} \times P^2, \quad
  \widehat{\mathrm{FP}} = \hat{f}_{\mathrm{FP}} \times P^2,
  \label{eq:patch_error_conversion}
\end{equation}
and summed over all $M = \lceil H/P \rceil \cdot \lceil W/P \rceil$ patches of a WSI of height $H$ and width $W$ to obtain the following slide-level estimates:
\begin{equation}
\begin{gathered}
  \widehat{\mathrm{FN}}^{\mathrm{WSI}} = \sum_{i=1}^{M} \widehat{\mathrm{FN}}_i, \quad
  \widehat{\mathrm{FP}}^{\mathrm{WSI}} = \sum_{i=1}^{M} \widehat{\mathrm{FP}}_i, \text{ and } \\
  \tau^{\mathrm{WSI}} = \sum_{i=1}^{M} \tau_i\,P^2.
\end{gathered}
\label{eq:wsi_error_aggregation}
\end{equation}
The predicted number of true-positive pixels is $\widehat{\mathrm{TP}}^{\mathrm{WSI}} = \tau^{\mathrm{WSI}} - \widehat{\mathrm{FP}}^{\mathrm{WSI}},$ from which the slide-level recall and precision are estimated as
\begin{equation}
  \widehat{\mathrm{Recall}} = \frac{\widehat{\mathrm{TP}}^{\mathrm{WSI}}}{\widehat{\mathrm{TP}}^{\mathrm{WSI}} + \widehat{\mathrm{FN}}^{\mathrm{WSI}}};\; %
  \widehat{\mathrm{Precision}} = \frac{\widehat{\mathrm{TP}}^{\mathrm{WSI}}}{\tau^{\mathrm{WSI}}}.
  \label{eq:wsi_metrics}
\end{equation}

\smallskip\noindent\textbf{Evaluation Metrics} For every patch, we have the ground-truth $f_{\mathrm{FN}}$ and $f_{\mathrm{FP}}$ calculated from the predicted and actual tumor mask and their predictions $\hat{f}_{\mathrm{FN}}$ and $\hat{f}_{\mathrm{FP}}$ from our trained regressors. For the receiver operating characteristic (ROC) analysis~\cite{roc}, we label a patch as an FN error if $f_{\mathrm{FN}} \geq \delta$ and as non-error otherwise, with $\delta = 0.05$.
FP labels are defined analogously.
Varying the threshold on $\hat{f}_{\mathrm{FN}}$ %
beyond which the FN error detector flags the patch as an error patch
traces an ROC curve for the 
FN error detector.
We obtain a similar ROC curve for the FP error detector by varying thresholds on $\hat{f}_{\mathrm{FP}}$.
The axes of these ROC curves are
\begin{equation}
  \begin{gathered}
    \mathrm{TPR} = \frac{\text{error patches flagged as errors}}{\text{all error patches}}, \\[4pt]
    \mathrm{FPR} = \frac{\text{non-error patches flagged as errors}}{\text{all non-error patches}}.
  \end{gathered}
\end{equation}
For both the error types (FN and FP), we report the area under these curves (AUROC).
We also report the root mean squared error (RMSE) between the predicted and the ground-truth fractions over all patches, for FN and FP separately. While AUROC measures how well the predictions rank error patches above non-error ones, RMSE measures how close the predicted fractions are to the actual values.

We aggregate $\hat{f}_{\mathrm{FN}}$ and $\hat{f}_{\mathrm{FP}}$ to slide-level recall and precision estimates as described in Eqs.~\eqref{eq:patch_error_conversion}, \eqref{eq:wsi_error_aggregation} and \eqref{eq:wsi_metrics}. Since there are far fewer slides than patches, and consequently very few slide-level failures, the ROC curve is noisy and unstable at slide level. We therefore report the Spearman correlation coefficient to measure how well the predicted values rank the slides, and the RMSE to measure how close the predicted recall and precision are to the actual values.

\section{Experiments}
\label{sec:exp}

\paragraph{Datasets and Annotations}
We used three groups of datasets. The first group contained whole-slide images (WSIs) of early- to late-stage OSCC from two clinical trial cohorts. OCAT~\cite{ocat}, supplemented with a small number of nasopharyngeal and oropharyngeal slides, was used for training, and N0~\cite{N0} as an in-distribution test cohort.

The second group contained three external head and neck squamous cell carcinoma
datasets: 468 diagnostic WSIs from TCGA HNSC~\cite{tcga} %
and two publicly available patch-level datasets, ORCA~\cite{orca} and
OCDC~\cite{ocdc}.
ORCA was derived from a subset of the TCGA HNSC diagnostic slides and provides
publicly available annotated masks.
TCGA HNSC also served as an out-of-distribution (OOD) test cohort for staining and scanner
shifts relative to the training data.

The third group contained two unannotated WSI datasets used exclusively for OOD evaluation. The first, Non-squamous OC, comprises 120 slides of non-squamous oral cavity tumors, representing a change in tumor type within the same anatomical site. The second, TCGA Multi organ, comprises 150 TCGA slides, 50 each from lung adenocarcinoma (LUAD), breast invasive carcinoma (BRCA) and kidney renal clear cell carcinoma (KIRC), representing changes in both tissue of origin and tumor type.

Three expert pathologists used a semi-automated workflow to annotate WSIs from the two clinical trial cohorts and TCGA HNSC. One of the three pathologists annotated each slide. An expert pathologist also visually reviewed each resulting semi automated pixel level mask and corrected it where necessary. The ground truth for TCGA HNSC is publicly available at our data portal: {\Urlmuskip=0mu\href{https://caib-dataportal.actrec.gov.in/document/unmanaged-data/list}{\nolinkurl{caib-dataportal.actrec.gov.in}}}.

\subsection{Implementation Details}
All three models, CNN-Seg, ViTL-Seg and UNI2H-Seg, were trained on 409 OCAT slides, split 85:15 into a training set and a validation set, referred to as \emph{OCAT train} and \emph{OCAT val} respectively. CNN-Seg was trained for 5 epochs and ViTL-Seg and UNI2H-Seg for 3 epochs. During training only, patches were augmented with random horizontal and vertical flips, random $90^\circ$ rotations ($p = 0.5$) and color jitter. Strong color jitter was applied to improve robustness to variation in scanners and staining protocols, encouraging the model to rely on tumor morphology rather than color.

Training batches were sampled in a stratified manner. For each training patch, the tumor fraction was computed as the proportion of the patch area labeled tumor epithelium. Patches without tumor formed one stratum, and patches containing tumor were divided into five density strata ($(0, 0.2)$, $[0.2, 0.4)$, $[0.4, 0.6)$, $[0.6, 0.8)$ and $[0.8, 1.0]$). Each batch contained patches from every stratum in roughly the same proportion as the full training set.

The networks were trained with a combined loss, $\mathcal{L} = 0.5\,\mathcal{L}_{\mathrm{CE}} + 0.5\,\mathcal{L}_{\mathrm{Dice}}$, where $\mathcal{L}_{\mathrm{CE}}$ is the pixel-wise cross-entropy over all three classes (background, non-tumor tissue and tumor epithelium) and $\mathcal{L}_{\mathrm{Dice}}$ is the soft Dice loss computed on the tumor-epithelium class only. Optimization used Adam~\cite{adam} with a cosine annealing schedule, updated every 500 iterations and decaying to zero by the end of training. CNN-Seg was trained with a batch size of 32, an initial learning rate of $1 \times 10^{-4}$ and dropout ($p = 0.4$) in the decoder. For ViTL-Seg and UNI2H-Seg, the pretrained ViT encoder was kept frozen and only the ViT-Adapter and decoder were trained, with a batch size of 16, initial learning rates of $3 \times 10^{-4}$ for the adapter and $1 \times 10^{-4}$ for the decoder, drop path ($p = 0.4$) in the adapter and dropout ($p = 0.4$) in the decoder. Because each epoch contained a large number of batches, each epoch was divided into two halves. At the end of each half, the model was evaluated on the validation set and its weights were saved. The checkpoint with the highest validation tumor Dice was selected as the final model. All experiments used a fixed random seed of 42. At inference, patches overlapped by 25\% for segmentation only and were stitched as in Section~\ref{sec:seg-models}. Our integration of the ViT-Adapter with UNI2-h builds on the public code of \citet{vitadapter} and \citet{cellvta}. The code for this work is available at {\Urlmuskip=0mu\href{https://github.com/TMC-ComputationalPathology/DUET-TumorSeg}{\nolinkurl{github.com/TMC-ComputationalPathology/DUET-TumorSeg}}}.

For both detectors, the 512-d CNN-Seg bottleneck vector, the 1024-d CLS token of ViTL-Seg and the 1536-d CLS token of UNI2H-Seg were processed as described in Section~\ref{sec:ood}. PCA reduced the CNN-Seg features to 50 dimensions and the features of both ViT-based models to 200, retaining 98\%, 92\% and 80\% of the feature variance for CNN-Seg, ViTL-Seg and UNI2H-Seg respectively. The dimensionality was chosen as a trade-off between three factors. Retaining more variance favours a higher dimension, whereas the number of training patches required to estimate the full covariance matrices of the GMM reliably, and the computational cost and time of fitting and scoring, both grow rapidly with it. A common variance threshold was therefore not imposed, since the variance of the ViT features, in particular those of UNI2-h, is spread over many more components. This choice does not favour UNI2-h, whose features retain the least variance after reduction. Nevertheless, they yield by far the best OOD detection results (Section~\ref{sec:results_ood}), so the reported gains are obtained despite the least favourable reduction. The GMM for OOD detection was fitted with 8 components. For in-distribution error detection, the two XGBoost regressors used 300 trees of maximum depth 6, a learning rate of 0.05, and row and column subsampling of 0.8, with all other parameters at their defaults and a squared-error loss function. 

\section{Results and Discussion}
\label{sec:result}

\subsection{Segmentation}
\label{sec:segmentation_results}
Table~\ref{tab:seg_results} compares the Dice, precision and recall of CNN-Seg, ViTL-Seg and UNI2H-Seg. UNI2H-Seg achieves the highest Dice on four of the five datasets and the highest recall on all of them, while ViTL-Seg has the highest precision on four of five datasets and the best Dice on OCDC. All three models were trained only on OCAT, which covers an Indian population and a small number of scanners. Nevertheless, every model, including CNN-Seg, generalizes to datasets from other populations and multiple scanner types, as shown by their performance on the TCGA HNSC, ORCA and OCDC cohorts.
\begin{table}[t]
  \centering
  \small
  \begin{tabular}{lcccc}
    \toprule
    Model & Params & GFLOPs & Patches/s & Peak mem. \\
    \midrule
    CNN-Seg   & 24M  & 14.5  & 2{,}523 & 0.9\,GB \\
    ViTL-Seg & 335M & 216.7 & 227     & 3.9\,GB \\
    UNI2H-Seg  & 741M & 478.5 & 135     & 6.8\,GB \\
    \bottomrule
  \end{tabular}
  \caption{Model size and inference cost measured on an NVIDIA H200 with a batch
    size of 32 and patch size 256. Detailed computation in Section~\ref{sec:supp_impl} of the supplementary material. %
  }
  \label{tab:cost}
\end{table}

Although UNI2H-Seg achieves the highest overall performance, its margin over CNN-Seg is modest, below 5 Dice points in every case, and CNN-Seg is ahead on OCDC. As Table~\ref{tab:cost} shows, this gain comes at a considerable cost.
UNI2H-Seg processes patches 19 times more slowly than CNN-Seg while needing 8 times the GPU memory. ViTL-Seg sits between the two in cost and matches CNN-Seg in Dice. For segmentation accuracy alone, the lighter model may therefore remain a reasonable choice for many clinical settings. Additional statistics and discussion of these results are given in Section~\ref{sec:supp_seg_results} of the supplementary material.
\begin{table}[t]
  \centering
  \footnotesize
  \setlength{\tabcolsep}{2.2pt}
  \begin{tabular}{@{}lccccccccc@{}}
    \toprule
    & \multicolumn{3}{c}{Dice} & \multicolumn{3}{c}{Precision} & \multicolumn{3}{c}{Recall} \\
    \cmidrule(lr){2-4} \cmidrule(lr){5-7} \cmidrule(lr){8-10}
    Dataset & C & V & U & C & V & U & C & V & U \\
    \midrule
    OCAT val  & 86.9 & 86.6 & \textbf{89.5} & 86.3 & 89.4 & 87.7 & 87.8 & 84.5 & 91.6 \\
    N0        & 82.3 & 82.5 & \textbf{85.2} & 80.1 & 83.1 & 81.9 & 87.2 & 84.4 & 91.1 \\
    TCGA HNSC & 81.2 & 82.2 & \textbf{86.0} & 84.1 & 88.0 & 86.8 & 82.5 & 81.1 & 88.1 \\
    ORCA      & 76.7 & 78.8 & \textbf{78.9} & 80.4 & 82.6 & 80.7 & 80.8 & 81.4 & 84.3 \\
    OCDC      & 79.2 & \textbf{81.6} & 78.5 & 79.7 & 78.9 & 75.5 & 88.6 & 91.4 & 91.6 \\
    \bottomrule
  \end{tabular}
    \caption{Tumor segmentation results in \% (mean over slides, or over images for ORCA and OCDC). C = CNN-Seg, V = ViTL-Seg, U = UNI2H-Seg. Best Dice per dataset in bold.}
  \label{tab:seg_results}
\end{table}

\subsection{Out-of-distribution detector}
\label{sec:results_ood}
Table~\ref{tab:ood_tpr} reports OOD detection at patch and WSI level. Our
feature-based score with the UNI2-h encoder performs best on every dataset at
both levels, and the margin over the second-best encoder is quite large.
On every dataset, UNI2H-Seg leads the next best encoder by at least 28 percentage points at patch level and 15 at slide level, and on the multi-organ set it flags every OOD slide.
The domain-specific foundation model thus clearly outperforms both the
general-purpose DINOv2 ViT-L and the fully trained ResNet34 for this task. This
contrast is striking given that all three encoders differ by less than five Dice
points on segmentation. For a pipeline that must know when not to trust its own
output, the case for a domain-specific self-supervised encoder is therefore
considerably stronger than segmentation accuracy alone would suggest. Across
encoders, our score beats the MC-dropout baseline in every case but two: 
TCGA HNSC with CNN-Seg and non-squamous oral cavity with ViTL-Seg, both at
whole slide level.
The MC-dropout scores, however, are 
often ordered counter to the degree of shift.
Further,
while non-squamous oral cavity slides share the tissue and differ only in tumor
type, and slides from other organs differ from the training data in both tissue
and tumor morphology,
yet MC-dropout flags fewer of the latter than of the former for every encoder at
both levels.
In contrast, our score follows the expected order, flagging the multi-organ set
most for all encoders except CNN-Seg at slide level. Notably, TCGA HNSC is flagged as OOD yet segmented well, which shows that being OOD does not imply segmentation failure. It only means that the output cannot be relied on until the model has been tested on that distribution.

\begin{figure}[t]
  \centering
  \includegraphics[width=0.9\linewidth]{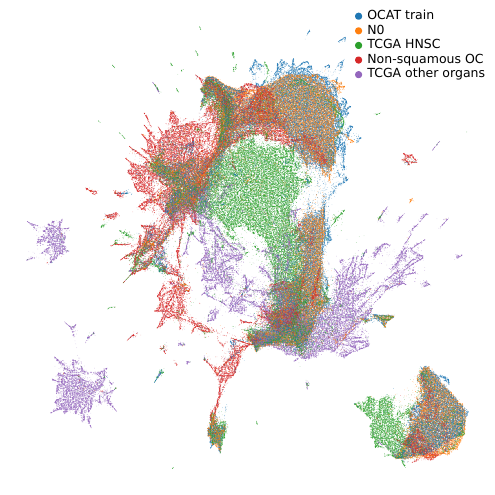}
  \caption{UMAP projection of the PCA-reduced UNI2H-Seg patch features, for a representative subsample of patches from each dataset. Training and N0 patches overlap, TCGA HNSC lies adjacent to them, while non-squamous OC and multi-organ patches occupy largely separate regions.}
  \vspace{-2mm}
  \label{fig:umap_uni2}
\end{figure}

To examine the UNI2H-Seg features more closely, we project the L2-normalised, PCA-reduced patch features to two dimensions with Uniform Manifold Approximation and Projection (UMAP)~\cite{umap}
(Figure~\ref{fig:umap_uni2}). The following three observations stand out:
\begin{itemize}
  \setlength{\itemsep}{0pt}
  \item The N0 patches, which come from the same hospital and scanners as the training data but were collected for different studies, lie almost entirely within the training distribution.
  \item TCGA HNSC, non-squamous oral cavity and the multi-organ fall largely outside the training distribution, and each occupies its own region, so the features separate not only in-distribution from OOD but also the different kinds of OOD from each other.
  \item The multi-organ set lies farthest from the training data, in line with it differing in both tissue and tumor morphology.
\end{itemize}
These properties do not appear in the CNN-Seg or ViTL-Seg features. In their UMAP projections, shown in Section~\ref{sec:supp_umap} of the supplementary material, all datasets are highly entangled, which is consistent with their much lower detection rates in Table~\ref{tab:ood_tpr}.

\begin{table}[t]
  \centering
  \footnotesize
  \setlength{\tabcolsep}{2.2pt}
  \begin{tabular}{@{}llcccccc@{}}
    \toprule
    & & \multicolumn{2}{c}{CNN-Seg} & \multicolumn{2}{c}{ViTL-Seg} & \multicolumn{2}{c}{UNI2H-Seg} \\
    \cmidrule(lr){3-4} \cmidrule(lr){5-6} \cmidrule(lr){7-8}
    & Dataset & Feat. & MC-d. & Feat. & MC-d. & Feat. & MC-d. \\
    \midrule
    \multirow{3}{*}{Patch} & TCGA HNSC   & 9.9  & 5.9  & 15.8 & 6.1  & \textbf{44.0}  & 7.7 \\
                           & Non-sq.\ OC & 19.4 & 8.4  & 24.6 & 8.9  & \textbf{54.6}  & 10.2 \\
                           & Multi-organ & 20.1 & 5.1  & 29.6 & 5.2  & \textbf{80.7}  & 6.9 \\
    \midrule
    \multirow{3}{*}{WSI}   & TCGA HNSC   & 23.7 & 27.4 & 40.8 & 24.8 & \textbf{95.1}  & 24.6 \\
                           & Non-sq.\ OC & 79.2 & 75.0 & 71.7 & 73.3 & \textbf{95.8}  & 61.7 \\
                           & Multi-organ & 67.3 & 35.3 & 84.7 & 23.3 & \textbf{100.0} & 34.0 \\
    \bottomrule
  \end{tabular}
\caption{OOD detection as $\mathrm{TPR}@\mathrm{FPR}_{5}$ in \%, at patch level and at WSI level using $s^{\mathrm{WSI}}_{\mathrm{mean}}$. Feat. = encoder-feature score (ours), MC-d. = MC-dropout baseline, Non-sq.\ OC = non-squamous OC, Multi-organ = TCGA multi-organ. Best value per row in bold.}
  \label{tab:ood_tpr}
\end{table}

\subsection{In-distribution error detector} 
\label{sec:indistribution_results}
Table~\ref{tab:fnfp_patch} reports the patch-level results of the in-distribution
error detector.
All three encoders separate FN and FP error patches from non-error patches with
AUROC above 0.9, and the differences between encoders are small.
Table~\ref{tab:fnfp_wsi} reports the slide-level recall and precision estimates
obtained by aggregating the patch predictions.
Here, different encoders are best on different datasets and metrics, but all of
them reach comparable Spearman correlation and RMSE.
Recall is estimated better than precision for every dataset and encoder, and in
most cases performance drops from OCAT val to N0.
Overall, aggregating patch estimates to slide level ranks slides reasonably
well, as reflected in the Spearman coefficients.
\begin{table}[h]
  \centering
  \footnotesize
  \setlength{\tabcolsep}{3pt}
  \begin{subtable}[t]{0.49\textwidth}
    \centering
    \begin{tabular}{llcccccc}
      \toprule
      & & \multicolumn{3}{c}{AUROC $\uparrow$} & \multicolumn{3}{c}{RMSE $\downarrow$} \\
      \cmidrule(lr){3-5} \cmidrule(lr){6-8}
      & Dataset & C & V & U & C & V & U \\
      \midrule
      \multirow{2}{*}{FN} & OCAT val & 0.909 & \textbf{0.915} & 0.906 & 0.046 & 0.051 & \textbf{0.041} \\
                          & N0       & 0.931 & \textbf{0.933} & 0.930 & 0.045 & 0.050 & \textbf{0.036} \\
      \midrule
      \multirow{2}{*}{FP} & OCAT val & \textbf{0.946} & 0.929 & 0.941 & 0.057 & \textbf{0.051} & 0.057 \\
                          & N0       & \textbf{0.949} & 0.938 & 0.946 & 0.079 & \textbf{0.075} & 0.080 \\
      \bottomrule
    \end{tabular}
    \caption{Patch level. AUROC for separating error patches from the rest, and RMSE of the predicted fraction.}
    \label{tab:fnfp_patch}
  \end{subtable}

  \begin{subtable}[t]{0.49\textwidth}
    \centering
    \begin{tabular}{llcccccc}
      \toprule
      & & \multicolumn{3}{c}{Spearman $\uparrow$} & \multicolumn{3}{c}{RMSE $\downarrow$} \\
      \cmidrule(lr){3-5} \cmidrule(lr){6-8}
      & Dataset & C & V & U & C & V & U \\
      \midrule
      \multirow{2}{*}{Recall}    & OCAT val & 0.872 & \textbf{0.873} & 0.825 & \textbf{0.027} & 0.031 & 0.030 \\
                                 & N0       & 0.780 & \textbf{0.806} & 0.763 & 0.069 & 0.079 & \textbf{0.065} \\
      \midrule
      \multirow{2}{*}{Precision} & OCAT val & 0.757 & 0.615 & \textbf{0.780} & \textbf{0.035} & 0.040 & 0.038 \\
                                 & N0       & \textbf{0.603} & 0.566 & 0.596 & \textbf{0.149} & 0.152 & 0.150 \\
      \bottomrule
    \end{tabular}
    \caption{Slide level. Spearman correlation and RMSE between predicted and actual recall and precision.}
    \label{tab:fnfp_wsi}
  \end{subtable}
  \caption{In-distribution error detection. C = CNN-Seg, V = ViTL-Seg, U = UNI2H-Seg. Best value per row in bold.}
  \label{tab:fnfp}
\end{table}

\section{Conclusion}
\label{sec:conclusion}

DUET makes whole-slide tumor segmentation uncertainty-aware by using the segmentation model’s own encoder embeddings to assess two complementary sources of failure. The first branch identifies patches that depart from the training distribution, while the second estimates local false-positive and false-negative fractions for patches within it, where rare morphologies can still lead to segmentation errors. Together, these signals accompany the tumor mask and could help pathologists prioritize regions for review. Prospective validation is needed to determine whether these signals improve review in routine clinical workflows.

An important observation from our work is that models with similar tumor segmentation accuracy can differ substantially in how well they recognize unfamiliar tissue (Sections ~\ref{sec:segmentation_results} and~\ref{sec:results_ood}). CNN-Seg, ViTL-Seg, and UNI2H-Seg performed comparably in detecting in-distribution segmentation failures (Section~\ref{sec:indistribution_results}), but UNI2H-Seg achieved the strongest out-of-distribution (OOD) discrimination despite only a modest gain in segmentation accuracy over CNN-Seg (Section~\ref{sec:segmentation_results} and \ref{sec:results_ood}). One possible explanation is that UNI2-h embeddings continued to distinguish tissue types after adapter injection, suggesting that pathology-specific pretraining helps retain information relevant to OOD detection. The Gaussian mixture model outperformed Monte Carlo dropout in nearly all evaluated settings. An important direction for future work is to obtain annotations for the OOD cohorts, as well as larger and more diverse external cohorts, to further explore how closely our OOD scores correlate with declines in segmentation accuracy.

An important potential consequence of the observation that UNI2H-Seg offers only a modest improvement in tumor segmentation accuracy over CNN-Seg is that CNN-Seg, owing to its lower computational requirements and robust performance across a large collection of whole-slide images, represents a viable and computationally efficient alternative for tumor segmentation in resource-constrained settings. Its tumor masks can also support downstream quantitative studies of tumor morphology. 
An interesting next step, therefore, is to prospectively validate CNN-Seg on slides encountered in routine clinical workflows to assess whether its segmentation performance is maintained.

\section*{Acknowledgments}
Harshit Kalra was supported by a generous donation from Premji Invest, aimed at enabling advances in astrophysics and science through the use of machine learning.

\section*{LLM Usage Statement}
ChatGPT and Claude were used for language editing and for parts of the code. All content, code and results were reviewed and verified by the authors, who take full responsibility for them. %
{
    \small
    \bibliographystyle{ieeenat_fullname}
    \bibliography{main}
}

\clearpage
\setcounter{page}{1}
\maketitlesupplementary
\setcounter{section}{0}
\renewcommand{\thesection}{S\arabic{section}}
\setcounter{figure}{0}
\renewcommand{\thefigure}{S\arabic{figure}}
\setcounter{table}{0}
\renewcommand{\thetable}{S\arabic{table}}

\section{ViT-Adapter Architecture for ViTL-Seg and UNI2H-Seg}
\label{sec:supp_vit_adapter}

\begin{figure*}[t]
  \centering
  \includegraphics[width=\textwidth]{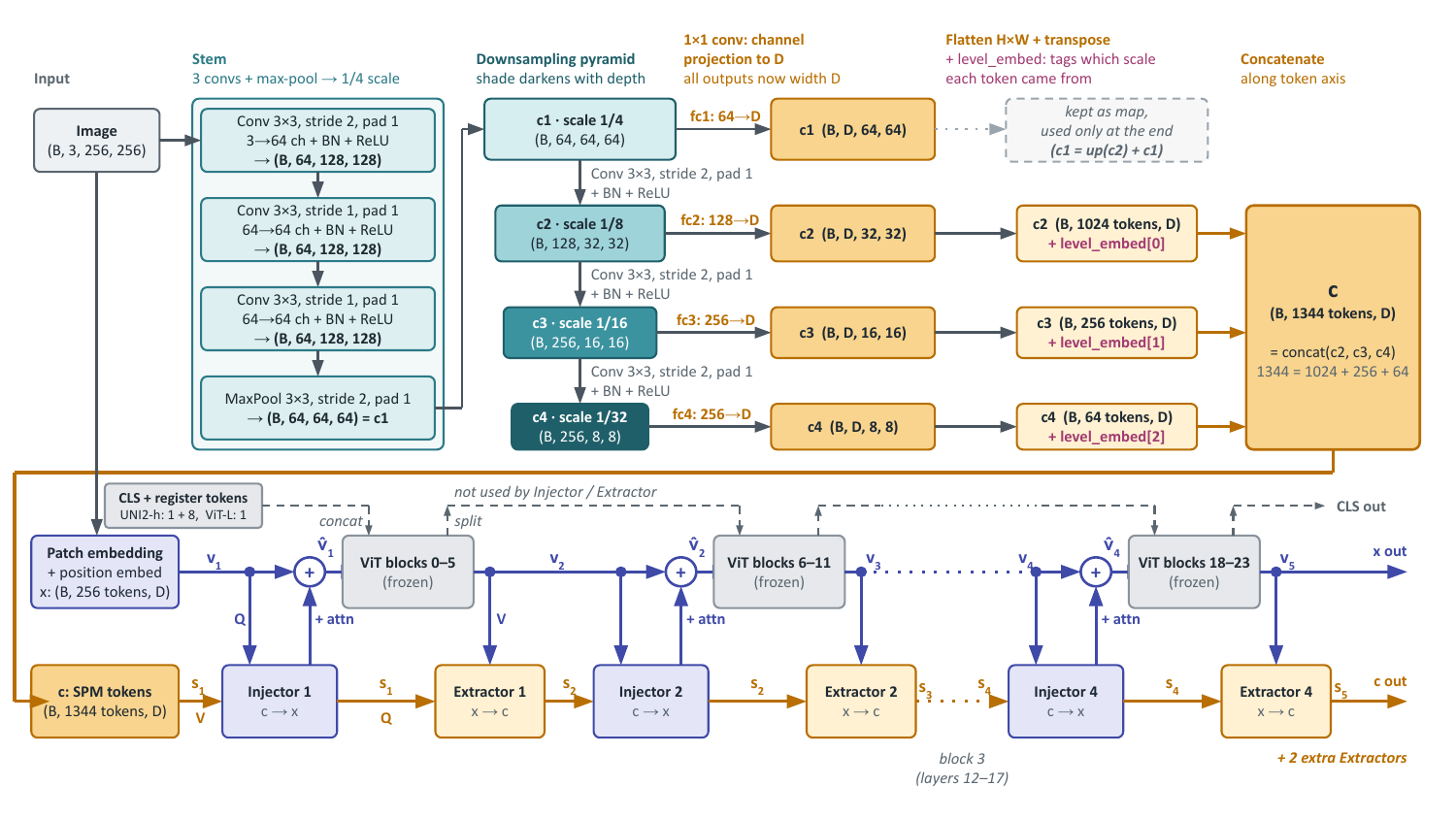}
  \caption{ViTL-Seg and UNI2H-Seg. The ViT encoder (frozen) is coupled to a U-Net-style decoder through a ViT-Adapter, whose spatial prior module provides feature maps at 1/4, 1/8, 1/16 and 1/32 resolution and whose injectors and extractors exchange information with the ViT tokens around each group of six transformer blocks.}
  \label{fig:vit_adapter}
\end{figure*}

  Recall that in the main paper, we evaluated three different segmentation
  models, each using a different encoder. Two of these encoders (UNI2-h and
  DINOv2 ViT-L) required a ViT-Adapter. %
This section explains how the ViT-Adapter~\cite{vitadapter} couples the frozen UNI2-h~\cite{uni} and DINOv2 ViT-L~\cite{dinov2, vit} encoders to the U-Net-style decoder in ViTL-Seg and UNI2H-Seg, as shown in Figure~\ref{fig:vit_adapter}. %
The $256 \times 256$ input patch follows two paths at once. The first is the
adapter's \emph{spatial prior module (SPM)}, a small CNN that turns the image
into multi-scale convolutional tokens $c$. The second is the frozen \emph{ViT}, which splits the image into patches and produces the ViT tokens $v$. Four \emph{interaction blocks} then let the two paths exchange information. We write $D$ for the ViT embedding dimension, which is 1024 for DINOv2 ViT-L and 1536 for UNI2-h.

\smallskip\noindent\textbf{Spatial prior module.} The $256 \times 256 \times 3$ input
first passes through a stem of three $3 \times 3$ convolutions with 64 channels and
one-pixel zero padding, the first with stride 2, each followed by batch
normalization and ReLU, giving a $128 \times 128 \times 64$ map. A $3 \times 3$ max-pooling
with stride 2 and one-pixel padding halves it again to $c_1$ at $64 \times 64 \times 64$,
i.e.\ 1/4 resolution. %
After the max-pooling, three further $3 \times 3$ convolutions with stride 2 and one-pixel zero padding are applied, all followed by batch normalization and ReLU. Each step halves the size, giving $c_2$ at $32 \times 32 \times 128$, $c_3$ at $16 \times 16 \times 256$ and $c_4$ at $8 \times 8 \times 256$, i.e.\ 1/8, 1/16 and 1/32 resolution.
A separate \(1 \times 1\) convolution is then used to convert each of \(c_1, c_{2},
c_3, c_4\) to have \(D\) channels. All four levels thus have \(D\) channels,
matching the dimensions of the ViT tokens. %
The maps $c_2$, $c_3$ and $c_4$ are flattened to $32 \times 32 = 1024$,
$16 \times 16 = 256$ and $8 \times 8 = 64$ tokens of dimension $D$. 
As done in the ViT-Adapter implementation of \cite{vitadapter}, a different
``level embedding'' signal is added to each of these \(D\)-dimensional tokens that
carries information about which of the resolution levels (\(c_2, c_3\) or
\(c_4\)) the token came from. %
(These level embedding signals are part of the learnable parameters of the
model.)
The three sets of tokens are then concatenated into a collection $c$ of $1344$
tokens. %
This collection enters the first interaction block as $s_1$.
The map $c_1$ is not flattened and does not take part in the interaction blocks.
It is kept as a $64 \times 64 \times D$ map and used only when the decoder inputs are
assembled.

\smallskip\noindent\textbf{ViT tokens.} The input to the ViT is first resized from $256 \times 256$ to $224 \times 224$ by bilinear interpolation, for the reason given at the end of this section. The ViT patch embedding cuts it into a $16 \times 16$ grid of $14 \times 14$-pixel patches and maps each to a $D$-dimensional vector. A learned position embedding is then added to each token, giving $v_1$ with 256 tokens. The CLS token and, for UNI2-h, the 8 register tokens are kept separate from all $v_i$. The $16 \times 16$ token grid of $v$ has the same spatial resolution as the SPM level $c_3$.

\smallskip\noindent\textbf{Interaction blocks.} 
There are four interaction blocks, each consisting of an injector, a group of
six frozen ViT blocks and an extractor, applied in this order. Neither $v$ nor
$s$ changes shape in a block. The injector and the extractor are both built on
deformable attention~\cite{deformattn}, and the extractor additionally contains
a feed-forward network. The injector uses the ViT tokens $v_i$ as queries,
samples values from the spatial tokens $s_i$ and adds the attention output to
$v_i$. Thus, the updated tokens \(\hat{v}_i\) are given by
\begin{equation}
  \hat{v}_i = v_i + \gamma \odot \mathrm{Attn}(v_i, s_i),
\end{equation}
where $\gamma$ is a learned parameter initialised at zero, so that nothing is injected
at the start of training. The updated tokens $\hat{v}_i$, together with the CLS token and, for UNI2-h, the 8 register tokens, then pass through six frozen transformer blocks of the pretrained ViT (blocks 0--5, 6--11, 12--17 and 18--23 for the four interaction blocks). The CLS and register tokens are then split off again, and the remaining 256 tokens form $v_{i+1}$. The CLS and register tokens are not used by the injector or the extractor. The extractor uses $s_i$ as queries, samples values from $v_{i+1}$ and adds the attention output to $s_i$:
\begin{equation}
  \hat{s}_i = s_i + \mathrm{Attn}(s_i, v_{i+1}).
\end{equation}
It then applies the convolutional feed-forward network to $\hat{s}_i$. Inside it, the tokens of each spatial level are reshaped to their 2-D map, passed separately through a depthwise $3 \times 3$ convolution, and flattened back, giving
\begin{equation}
  s_{i+1} = \hat{s}_i + \mathrm{FFN}(\hat{s}_i).
\end{equation}
The ViT tokens are not modified by the extractor. 
As in the implementation of \cite{vitadapter},
after the fourth interaction block, two additional extractors are applied, both using $v_5$ as values. %

\smallskip\noindent\textbf{Assembling the decoder inputs.} The output spatial token
$s_5$ is split back into three levels and reshaped to maps at
$32 \times 32$, $16 \times 16$ and $8 \times 8$, giving $c_2$, $c_3$ and $c_4$.
The highest resolution map is recovered from the stored $c_1$ and the upsampled $c_2$,
\begin{equation}
  c_1 \leftarrow c_1 + \mathrm{up}(c_2),
\end{equation}
where $\mathrm{up}$ is a $2 \times 2$ transposed convolution. The ViT tokens after
each interaction block, $v_2$ to $v_5$, are reshaped to $16 \times 16$ maps and added
to the four levels of the adapter output,
\begin{gather}
  c_1 \leftarrow c_1 + \mathrm{resize}_{4}(v_2), \notag \\
  c_2 \leftarrow c_2 + \mathrm{resize}_{2}(v_3), \notag \\
  c_3 \leftarrow c_3 + v_4, \notag \\
  c_4 \leftarrow c_4 + \mathrm{resize}_{1/2}(v_5),
\label{eq:vit_add}
\end{gather}
where $\mathrm{resize}_k$ bilinearly resamples %
the $16 \times 16$ token map by a factor of $k$ and $c_3$ receives the map unchanged. Each of the four
maps is batch-normalized and passed to the decoder, with $c_4$ at 1/32 as the
bottleneck and $c_1$, $c_2$ and $c_3$ via the skip connections.

\smallskip\noindent\textbf{Why the ViT input is resized.} As described in Section~\ref{sec:seg-models} of the main paper, only the input to the ViT is resized from $256 \times 256$ to $224 \times 224$, while the SPM receives the original $256 \times 256$ patch. The additions in Equation~\eqref{eq:vit_add} combine the ViT token grid elementwise with the SPM maps. Since $c_3$ lies at 1/16 of the SPM input, i.e.\ $16 \times 16$, the ViT must produce a $16 \times 16$ token grid for the addition to $c_3$. With a patch size of 16, a $256 \times 256$ input already gives this grid. With a patch size of 14, as in UNI2-h and DINOv2 ViT-L, %
a $256 \times 256$ input would give an $18 \times 18$ grid. Rather than altering the adapter to handle a mismatched grid, we leave its architecture unchanged and resize only the ViT input to $224 \times 224$ by bilinear interpolation, which restores the $16 \times 16$ grid. For UNI2-h, whose native input size is 224, a side effect is that its learned position embeddings are used without interpolation. For DINOv2 ViT-L, whose position embeddings are stored for a $37 \times 37$ grid, they are bicubically interpolated to $16 \times 16$.

\section{Detailed Segmentation Results}
\label{sec:supp_seg_results}

\begin{table*}[t]
  \centering
  \small
  \setlength{\tabcolsep}{3pt}
  \begin{tabular}{lccccccccc}
    \toprule
    & \multicolumn{3}{c}{Dice} & \multicolumn{3}{c}{Precision} & \multicolumn{3}{c}{Recall} \\
    \cmidrule(lr){2-4} \cmidrule(lr){5-7} \cmidrule(lr){8-10}
    Dataset & C & V & U & C & V & U & C & V & U \\
    \midrule
    OCAT val  & $86.9 \pm 6.7$  & $86.6 \pm 7.7$  & $\mathbf{89.5 \pm 5.4}$  & $86.3 \pm 6.1$  & $\mathbf{89.4 \pm 5.6}$  & $87.7 \pm 6.1$  & $87.8 \pm 8.2$  & $84.5 \pm 10.0$ & $\mathbf{91.6 \pm 5.9}$ \\
    N0        & $82.3 \pm 14.7$ & $82.5 \pm 14.6$ & $\mathbf{85.2 \pm 13.9}$ & $80.1 \pm 17.1$ & $\mathbf{83.1 \pm 16.6}$ & $81.9 \pm 16.8$ & $87.2 \pm 11.6$ & $84.4 \pm 13.4$ & $\mathbf{91.1 \pm 9.9}$ \\
    TCGA HNSC & $81.2 \pm 19.1$ & $82.2 \pm 18.5$ & $\mathbf{86.0 \pm 17.2}$ & $84.1 \pm 17.9$ & $\mathbf{88.0 \pm 16.8}$ & $86.8 \pm 16.6$ & $82.5 \pm 17.6$ & $81.1 \pm 16.8$ & $\mathbf{88.1 \pm 13.5}$ \\
    ORCA      & $76.7 \pm 21.3$ & $78.8 \pm 18.8$ & $\mathbf{78.9 \pm 19.3}$ & $80.4 \pm 12.9$ & $\mathbf{82.6 \pm 12.0}$ & $80.7 \pm 12.9$ & $80.8 \pm 25.0$ & $81.4 \pm 22.3$ & $\mathbf{84.3 \pm 22.8}$ \\
    OCDC      & $79.2 \pm 22.7$ & $\mathbf{81.6 \pm 19.1}$ & $78.5 \pm 22.3$ & $\mathbf{79.7 \pm 15.6}$ & $78.9 \pm 15.1$ & $75.5 \pm 18.3$ & $88.6 \pm 25.3$ & $91.4 \pm 20.1$ & $\mathbf{91.6 \pm 22.2}$ \\
    \bottomrule
  \end{tabular}
  \caption{Tumor segmentation results in \% (mean $\pm$ standard deviation over slides or over images for ORCA and OCDC). Full version of Table~\ref{tab:seg_results} in the main paper. C = CNN-Seg, V = ViTL-Seg, U = UNI2H-Seg. Best value per metric and dataset in bold.}
  \label{tab:supp_seg_std}
\end{table*}

\begin{table*}[t]
  \centering
  \small
  \setlength{\tabcolsep}{3pt}
  \begin{tabular}{lccccccccc}
    \toprule
    & \multicolumn{3}{c}{Dice} & \multicolumn{3}{c}{Precision} & \multicolumn{3}{c}{Recall} \\
    \cmidrule(lr){2-4} \cmidrule(lr){5-7} \cmidrule(lr){8-10}
    Dataset & C & V & U & C & V & U & C & V & U \\
    \midrule
    OCAT val  & 88.7 (6.3)  & 88.4 (5.7)  & \textbf{90.9 (4.6)}  & 87.7 (7.5)  & \textbf{90.8 (6.7)}  & 89.6 (6.4)  & 90.1 (8.0)  & 86.4 (8.6)  & \textbf{93.2 (6.2)} \\
    N0        & 87.8 (12.4) & 88.0 (12.6) & \textbf{90.3 (10.6)} & 86.7 (15.6) & \textbf{89.3 (11.9)} & 88.3 (12.8) & 91.1 (9.7)  & 88.7 (11.6) & \textbf{94.5 (6.6)} \\
    TCGA HNSC & 87.4 (11.6) & 88.4 (10.7) & \textbf{91.1 (7.8)}  & 89.7 (12.2) & \textbf{93.2 (8.5)}  & 92.0 (7.8)  & 88.7 (12.6) & 86.4 (13.0) & \textbf{91.9 (7.4)} \\
    ORCA      & 83.9 (17.0) & 84.5 (15.0) & \textbf{85.3 (15.9)} & 84.2 (15.9) & \textbf{85.7 (14.1)} & 84.0 (16.4) & 91.1 (16.5) & 90.6 (16.0) & \textbf{93.5 (12.0)} \\
    OCDC      & \textbf{86.8 (15.4)} & 86.6 (14.2) & 85.6 (17.5) & \textbf{82.0 (18.3)} & 80.9 (18.0) & 79.0 (19.2) & \textbf{99.2 (4.2)} & 98.4 (5.2)  & 99.0 (2.8) \\
    \bottomrule
  \end{tabular}
  \caption{Tumor segmentation results in \% as median (interquartile range) over slides or over images for ORCA and OCDC. C = CNN-Seg, V = ViTL-Seg, U = UNI2H-Seg. Best value per metric and dataset in bold.}
  \label{tab:supp_seg_median}
\end{table*}

This section complements the segmentation results in Section~\ref{sec:segmentation_results} of the main paper with further summary statistics over slides. Table~\ref{tab:supp_seg_std} reports means and standard deviations, and Table~\ref{tab:supp_seg_median} medians and interquartile ranges. The median gives largely the same picture as the mean. UNI2H-Seg has the highest median Dice and recall on four of the five datasets each, and ViTL-Seg the highest median precision on four.

The median exceeds the mean in every cell of the two tables. The gap is small on OCAT val, between one and two points, but reaches five to eight Dice points on the test and external cohorts. The per-slide distributions are therefore left-skewed, with a minority of poorly segmented slides pulling the mean down while the typical slide is segmented considerably better than the mean suggests. The skew is smaller for UNI2H-Seg on the three WSI cohorts, where it has both the smallest mean--median gap and the smallest interquartile range in Dice. This advantage does not carry over to ORCA and OCDC, where ViTL-Seg has the smallest gap and interquartile range.

\section{Model Size and Inference Cost}
\label{sec:supp_impl}
Table~\ref{tab:cost} of the main paper reports the parameter count, FLOPs,
inference throughput and peak GPU memory of the three segmentation models. This
section describes how these values were computed. All measurements are made on a
single NVIDIA H200 GPU. Parameter counts are computed as \texttt{sum(p.numel()
  for p in model.parameters())}, which includes both trainable and frozen
encoder weights. FLOPs are counted for one $256\times256$ patch, with one
multiply-add counted as two FLOPs, using PyTorch's \texttt{FlopCounterMode}
cross-checked against flop-counts reported by the \texttt{fvcore} library. In
the implementation by \citet{vitadapter}, the multi-scale deformable attention
core is a custom CUDA kernel that neither tool can see, so its FLOPs are estimated analytically as
$5 \cdot N \cdot L_q \cdot n_h \cdot d_h \cdot L \cdot n_p$ multiply-adds. Here, the factor of five includes
a contribution of four for bilinear sampling and one for the weighted sum per
sampled value, $N$ is the batch size, $L_q$ the number of queries, $n_h$ the number of attention heads, $d_h$ the number of channels per head, $L$ the number of feature levels and $n_p$ the number of sampling points per head and level. Peak
memory and throughput are measured with the trained checkpoints, on one fixed
batch of 32 patches of $256\times256$ pixels read from a training slide. All models
run in fp32 with TF32 enabled for matrix multiplications and cuDNN convolutions,
cuDNN benchmark mode on, and \texttt{torch.no\_grad()}. Peak memory is the value
of \texttt{torch.cuda.max\_memory\_allocated()} over one forward pass, taken
after an untimed pass. Throughput is the number of patches processed per second.
We compute it as the total number of patches in 300 forward passes of the same
batch divided by their total time, measured after 50 warm-up passes, with CUDA
synchronisation at the start and end of the timing. It covers the model forward
pass only and excludes data loading and the softmax. Models are measured one at
a time, and GPU memory is released between them.

\section{MC-Dropout Baseline: List of the 16 Statistics Used}
\label{sec:supp_mcd_feats}
As described in Section~\ref{sec:ood} of the main paper, the MC-dropout baseline
encodes each patch once, runs the decoder 10 times with dropout active, averages
the softmax outputs and computes the per-pixel entropy of the average,
normalized by $\ln 3$. This gives a $P \times P$ uncertainty map $u$ with values
$u_{i,j} \in [0,1]$ for $i, j = 1, \dots, P$. The map is summarized by 16
statistics that were proposed by \citet{spatialaware2026}, whose implementation
we also use. We now describe this set of statistics.

\smallskip\noindent\textbf{Direct statistics.} Seven quantities are computed directly from $u$, with BCA, ICA and QFR additionally using the predicted segmentation mask.
\begin{description}
  \setlength{\itemsep}{0pt}
  \item[Global average] Mean uncertainty over all pixels of the patch.
  \item[Patch-level maximum average] Mean uncertainty within a $k \times k$ pixel window slid with stride 1 over the patch, followed by the maximum over all window positions.
  \item[Above-threshold average] Mean uncertainty of the pixels with $u_{i,j} > T$, set to zero if no pixel exceeds $T$.
  \item[Above-quantile average] Mean of the top $1-q$ fraction of uncertainty values, regardless of their absolute magnitude.
  \item[Balanced class average (BCA)] Mean uncertainty computed separately for each predicted foreground class (non-tumor tissue and tumor epithelium) and averaged with equal class weights.
  \item[Imbalanced class average (ICA)] As BCA, but with class weights proportional to class size.
  \item[Quantile foreground ratio (QFR)] The uncertainty values of the patch are sorted in descending order, and QFR averages the top $n$, where $n$ is the number of pixels predicted as foreground.
\end{description}

\smallskip\noindent\textbf{Spatial-measure maps.} We further derive three spatial-measure maps from the entropy map $u$, each capturing a different aspect of how uncertainty is arranged within the patch. For each, a $3 \times 3$ window is slid with stride 1 over $u$, reflect-padded by one pixel, and a local value in $[0,1]$ is computed for every window. This yields a $P \times P$ spatial-measure map $w$ with values $w_{i,j}$.
\begin{description}
  \setlength{\itemsep}{0pt}
  \item[Moran's I] In each window, Moran's I measures whether neighbouring pixels, those sharing an edge (up, down, left, right), have similar uncertainty, with negative values clipped to zero. High values indicate that uncertainty forms smooth, clustered regions, and values near zero indicate spatially random uncertainty.
  \item[Edge density score (EDS)] In each window, the Sobel gradient magnitude is computed, and EDS is the fraction of the nine pixels whose gradient magnitude exceeds 0.2. Higher values indicate more boundaries or sharp transitions.
  \item[Shannon entropy] In each window, the nine uncertainty values are binned into four equal bins on $[0,1]$, and the local entropy is $-\frac{1}{\ln 4}\sum_{b=1}^{4} p_b \ln p_b$, where $p_b$ is the fraction of values in bin $b$. Higher values indicate more varied uncertainty, lower values more uniform regions.
\end{description}

\smallskip\noindent\textbf{Spatial mass ratio.}  Each spatial-measure map is first multiplied pixel-wise with the uncertainty map, giving a weighted map $u_{i,j} w_{i,j}$ that is large only where a pixel is both uncertain and lies in a region with a high spatial-measure value. This weighted map is then reduced to a single statistic, the spatial mass ratio (SMR), which is the fraction of total uncertainty that falls in such regions,
\begin{equation}
  \mathrm{SMR} = \frac{\sum_{i,j} u_{i,j}\, w_{i,j}}{\sum_{i,j} u_{i,j}} \in [0,1].
\end{equation}
An SMR close to 0 means that uncertainty is concentrated in regions of low spatial structure, and close to 1 that it is concentrated in regions of strong spatial structure. One SMR is computed for each of the three maps.
The 16 resulting statistics are summarized below.

\smallskip
\noindent\textbf{Summary of the 16 statistics}
\begin{center}
  \footnotesize
  \begin{tabular}{@{}llc@{}}
    \toprule
    Quantity & Parameters & Count \\
    \midrule
    Global average              & --                         & 1 \\
    Above-threshold average     & $T = 0.3, 0.5, 0.7$         & 3 \\
    Above-quantile average      & $q = 0.60, 0.75, 0.90$      & 3 \\
    Patch-level maximum average & $k = 10, 20, 50$            & 3 \\
    BCA                         & --                         & 1 \\
    ICA                         & --                         & 1 \\
    QFR                         & --                         & 1 \\
    Moran's I                   & $3 \times 3$ window         & 1 \\
    EDS                         & $3 \times 3$ window         & 1 \\
    Shannon entropy             & $3 \times 3$ window         & 1 \\
    \midrule
    Total                       &                            & 16 \\
    \bottomrule
  \end{tabular}
\end{center}

\section{WSI-Level OOD Detection with Alternative Aggregations}
\label{sec:supp_wsi_agg}
Section~\ref{sec:results_ood} of the main paper reports slide-level OOD detection with the mean aggregation $s^{\mathrm{WSI}}_{\mathrm{mean}}$. Here we check whether those results hold for the mode and fraction aggregations, shown in Tables~\ref{tab:supp_wsi_mode} and~\ref{tab:supp_wsi_frac}. To compute $s^{\mathrm{WSI}}_{\mathrm{mode}}$, the NLL scores of all patches in a WSI are binned into a histogram that starts at the lowest score in that WSI. The bin width is the same for all WSIs and is set to $(p_{99.5} - p_{0.5})/N_{\mathrm{bins}}$, where $p_{0.5}$ and $p_{99.5}$ are the 0.5th and 99.5th percentiles of all the training patch scores and $N_{\mathrm{bins}} = \text{50}$. The mode is the centre of the most populated bin. The main conclusions that were drawn using $s^{\mathrm{WSI}}_{\mathrm{mean}}$ are unchanged. Under both aggregations, UNI2H-Seg with our feature-based score flags the most OOD slides on every dataset, and our score outperforms the MC-dropout baseline in every case except CNN-Seg on non-squamous oral cavity with the mode aggregation. MC-dropout again flags fewer multi-organ than non-squamous oral cavity slides for every encoder, whereas our score flags the multi-organ set most for all encoders under the fraction aggregation and for ViTL-Seg and UNI2H-Seg under the mode aggregation.
\begin{table}[t]
  \centering
  \footnotesize
  \setlength{\tabcolsep}{2.2pt}
  \begin{tabular}{@{}lcccccc@{}}
    \toprule
    & \multicolumn{2}{c}{CNN-Seg} & \multicolumn{2}{c}{ViTL-Seg} & \multicolumn{2}{c}{UNI2H-Seg} \\
    \cmidrule(lr){2-3} \cmidrule(lr){4-5} \cmidrule(lr){6-7}
    Dataset & Feat. & MC-d. & Feat. & MC-d. & Feat. & MC-d. \\
    \midrule
    TCGA HNSC   & 28.0 & 8.3  & 27.6 & 10.3 & \textbf{91.7} & 11.5 \\
    Non-sq.\ OC & 60.0 & 62.5 & 65.0 & 48.3 & \textbf{91.7} & 42.5 \\
    Multi-organ & 56.0 & 40.0 & 65.3 & 18.7 & \textbf{98.7} & 26.7 \\
    \bottomrule
  \end{tabular}
  \caption{WSI-level OOD detection as $\mathrm{TPR}@\mathrm{FPR}_{5}$ in \% using the mode aggregation $s^{\mathrm{WSI}}_{\mathrm{mode}}$, in the same format as Table~\ref{tab:ood_tpr} of the main paper. Feat. = encoder-feature score (ours), MC-d. = MC-dropout baseline, Non-sq.\ OC = non-squamous oral cavity, Multi-organ = TCGA multi-organ. Best value per row in bold.}
  \label{tab:supp_wsi_mode}
\end{table}

\begin{table}[t]
  \centering
  \footnotesize
  \setlength{\tabcolsep}{2.2pt}
  \begin{tabular}{@{}lcccccc@{}}
    \toprule
    & \multicolumn{2}{c}{CNN-Seg} & \multicolumn{2}{c}{ViTL-Seg} & \multicolumn{2}{c}{UNI2H-Seg} \\
    \cmidrule(lr){2-3} \cmidrule(lr){4-5} \cmidrule(lr){6-7}
    Dataset & Feat. & MC-d. & Feat. & MC-d. & Feat. & MC-d. \\
    \midrule
    TCGA HNSC   & 35.0 & 16.7 & 54.1 & 19.9 & \textbf{93.8}  & 30.3 \\
    Non-sq.\ OC & 76.7 & 35.0 & 70.8 & 55.0 & \textbf{95.8}  & 63.3 \\
    Multi-organ & 78.0 & 14.7 & 80.7 & 13.3 & \textbf{100.0} & 20.0 \\
    \bottomrule
  \end{tabular}
  \caption{WSI-level OOD detection as $\mathrm{TPR}@\mathrm{FPR}_{5}$ in \% using the fraction aggregation $s^{\mathrm{WSI}}_{\mathrm{frac}}$, in the same format as Table~\ref{tab:supp_wsi_mode}. Best value per row in bold.}
  \label{tab:supp_wsi_frac}
\end{table}

\begin{figure*}[t]
  \centering
  \begin{subfigure}[b]{0.48\textwidth}
    \includegraphics[width=\linewidth]{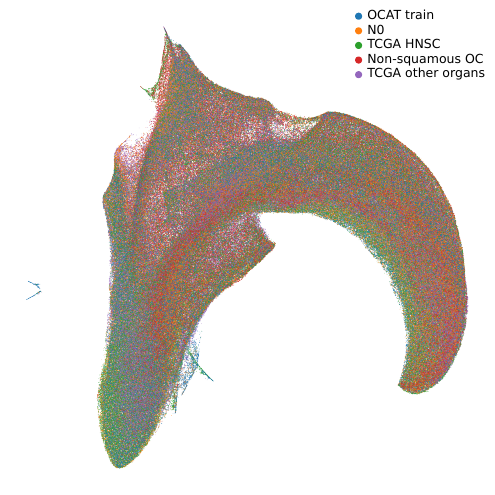}
    \caption{CNN-Seg}
    \label{fig:umap_resnet}
  \end{subfigure}
  \hfill
  \begin{subfigure}[b]{0.48\textwidth}
    \includegraphics[width=\linewidth]{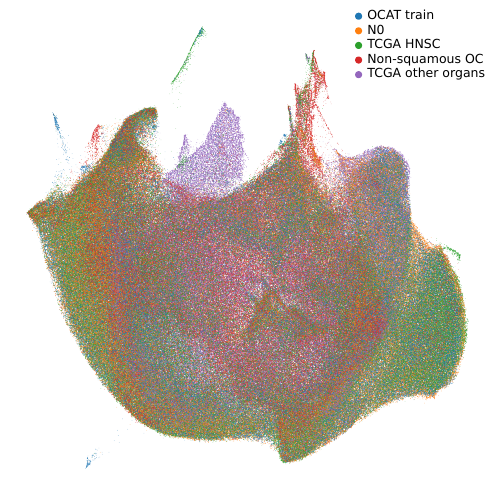}
    \caption{ViTL-Seg}
    \label{fig:umap_vitl}
  \end{subfigure}
  \caption{UMAP projections of the PCA-reduced patch features of CNN-Seg and ViTL-Seg, for a representative subsample of patches from each dataset. In contrast to the UNI2H-Seg features in Figure~\ref{fig:umap_uni2} of the main paper, the datasets are largely entangled for both encoders.}
  \label{fig:umap_others}
\end{figure*}

\section{Tumor-Fraction Ablation for the In-Distribution Error Detector}
\label{sec:supp_tau_ablation}
As motivated in Section~\ref{sec:in-distribution} of the main paper, the in-distribution error detector receives the predicted tumor fraction $\tau$ alongside the patch features, since $\tau$ bounds how large the false-negative and false-positive fractions of a patch can be. To measure its contribution, we retrained the regressors without $\tau$ and compare both variants in Table~\ref{tab:supp_tau_ablation}. Adding $\tau$ improves the results in all 24 comparisons, covering both error types, both datasets, all three encoders, and both AUROC and RMSE. The effect is consistent but small, with AUROC increasing by 0.003 to 0.010 and RMSE decreasing by at most 0.002. The patch features therefore carry most of the information needed to predict segmentation errors, and $\tau$ adds a modest refinement.
\begin{table}[t]
  \centering
  \footnotesize
  \setlength{\tabcolsep}{2.5pt}
  \begin{tabular}{@{}lllcccccc@{}}
    \toprule
    & & & \multicolumn{3}{c}{AUROC $\uparrow$} & \multicolumn{3}{c}{RMSE $\downarrow$} \\
    \cmidrule(lr){4-6} \cmidrule(lr){7-9}
    & Dataset & $\tau$ & C & V & U & C & V & U \\
    \midrule
    \multirow{4}{*}{FN} & \multirow{2}{*}{OCAT val} & \checkmark & 0.909 & 0.915 & 0.906 & 0.046 & 0.051 & 0.041 \\
                        &                           & --         & 0.905 & 0.909 & 0.900 & 0.046 & 0.052 & 0.042 \\
                        & \multirow{2}{*}{N0}       & \checkmark & 0.931 & 0.933 & 0.930 & 0.045 & 0.050 & 0.036 \\
                        &                           & --         & 0.926 & 0.927 & 0.925 & 0.046 & 0.052 & 0.036 \\
    \midrule
    \multirow{4}{*}{FP} & \multirow{2}{*}{OCAT val} & \checkmark & 0.946 & 0.929 & 0.941 & 0.057 & 0.051 & 0.057 \\
                        &                           & --         & 0.942 & 0.919 & 0.933 & 0.058 & 0.052 & 0.059 \\
                        & \multirow{2}{*}{N0}       & \checkmark & 0.949 & 0.938 & 0.946 & 0.079 & 0.075 & 0.080 \\
                        &                           & --         & 0.944 & 0.932 & 0.940 & 0.080 & 0.075 & 0.081 \\
    \bottomrule
  \end{tabular}
  \caption{Patch-level in-distribution error detection with and without the predicted tumor fraction $\tau$ as an additional input. C = CNN-Seg, V = ViTL-Seg, U = UNI2H-Seg.}
  \label{tab:supp_tau_ablation}
\end{table}

\section{UMAP Projections for CNN-Seg and ViTL-Seg, and Subsampling Procedure}

\begin{figure*}[t]
  \centering
  \begin{subfigure}[b]{0.32\textwidth}
    \includegraphics[width=\linewidth]{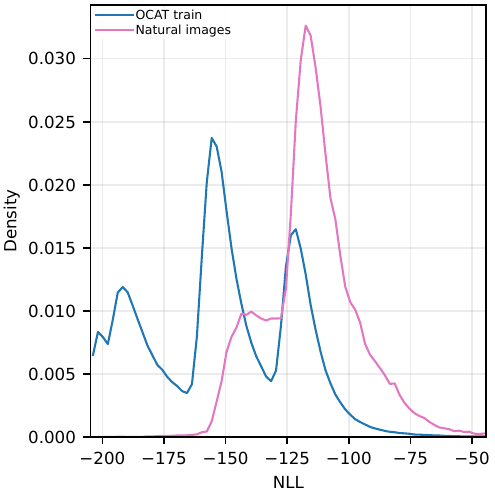}
    \caption{CNN-Seg}
    \label{fig:natural_cnn}
  \end{subfigure}
  \hfill
  \begin{subfigure}[b]{0.32\textwidth}
    \includegraphics[width=\linewidth]{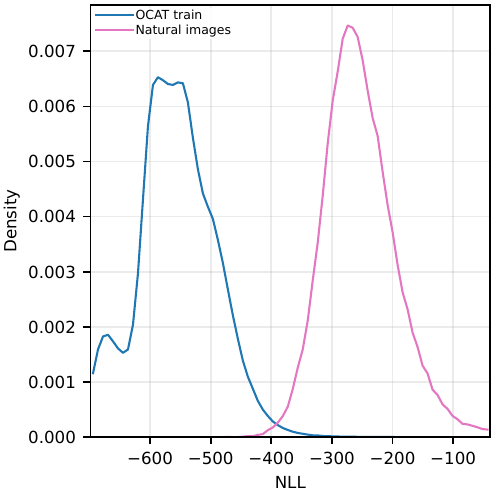}
    \caption{ViTL-Seg}
    \label{fig:natural_vitl}
  \end{subfigure}
  \hfill
  \begin{subfigure}[b]{0.32\textwidth}
    \includegraphics[width=\linewidth]{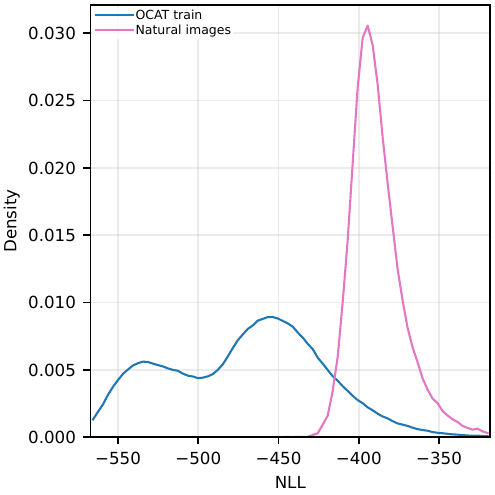}
    \caption{UNI2H-Seg}
    \label{fig:natural_uni2}
  \end{subfigure}
\caption{Distribution of the GMM negative log-likelihood for OCAT training patches and random $256 \times 256$ natural images. The NLL scale differs between encoders.}
  \label{fig:supp_natural}
\end{figure*}

\label{sec:supp_umap}
To visualize how each encoder represents the different datasets, we project the PCA-reduced patch features, 50-dimensional for CNN-Seg and 200-dimensional for ViTL-Seg and UNI2H-Seg, to two dimensions with UMAP. The projection for UNI2H-Seg is discussed in Section~\ref{sec:results_ood} of the main paper. Here we show the projections for the other two encoders and describe how the plotted points were selected for all three projections, including the one in the main paper.

\smallskip\noindent\textbf{Subsampling.} Most datasets contain on the order of a million patches, which makes fitting UMAP on all of them computationally expensive. We subsample at two levels. First, we cap each dataset at 200{,}000 randomly sampled patches, and datasets with fewer patches are used in full. At this cap, repeating the projection with three different random seeds gave the same overall structure, which indicates that the capped subsets represent the distribution of full datasets. The second level is applied after the 2-d projections are done by UMAP and only for plotting. About 950{,}000 projected points in a single plot overlap so heavily that the structure becomes hard to read. We therefore divide the 2D embedding space into a $200 \times 200$ grid and keep at most 10 points per dataset in each grid cell. The resulting figures show the shape and extent of the region each dataset occupies in the embedding, but not how densely it is populated. Within each cell, every dataset present is shown with up to the same number of points, which keeps sparse datasets and low-density regions visible but means the figures should not be read as showing relative density. We therefore used them only to compare where the datasets lie and whether their regions are separated, and quantified the degree of separation with $\mathrm{TPR}@\mathrm{FPR}_{5}$ in Table~\ref{tab:ood_tpr} of the main paper.

\smallskip\noindent\textbf{Projections.} Figure~\ref{fig:umap_others} shows the projections for CNN-Seg and ViTL-Seg. For CNN-Seg, all datasets occupy the same region and are fully entangled. For ViTL-Seg, the embedding has a large central body and several smaller regions that extend out from its border. Part of the multi-organ patches lies in such outer regions at the top centre, and part of the non-squamous oral cavity patches in outer regions at the top right. These outer regions contain few patches from the other datasets. The remaining multi-organ and non-squamous oral cavity patches stay in the central body and overlap with the training, N0 and TCGA HNSC patches. For both encoders, most patches of all datasets therefore remain entangled, consistent with Section~\ref{sec:results_ood} of the main paper, and only small parts of the multi-organ and non-squamous oral cavity sets lie apart, in the outer regions of the ViTL-Seg embedding.

\section{Natural-Image OOD Experiment}
\label{sec:supp_natural}
Before defining the three kinds of OOD used in the main paper, we started from
the clearest possible case of OOD input: which is when the input image is not a
pathological image at all but instead comes from ``natural'' image datasets such as
\texttt{Places365}, %
\texttt{Textures}, %
\texttt{iNaturalist}, %
and \texttt{OpenImage-O}. %
Of course, the practical relevance of such images for a computational pathology
model is limited, since such natural images are unlikely to be given to a model
for tumor segmentation. However, such images gave us an unambiguous first definition of
OOD at a point when the definition for histopathology data was still unclear,
and they motivated the later experiments. Figure~\ref{fig:supp_natural} compares
the GMM negative log-likelihood of OCAT training patches and random
$256 \times 256$ natural images for each encoder. For ViTL-Seg, the two distributions
are clearly separated. For UNI2H-Seg, natural images also lie at the high-NLL
end, but they overlap the long right tail of the training distribution. For
CNN-Seg, they overlap the bulk of the training distribution. Natural images are
therefore separated most clearly by ViTL-Seg, in contrast to the histopathology
OOD sets of the main paper, where UNI2H-Seg is best. One plausible explanation
is that each encoder's feature space reflects what it was trained to
distinguish. Self-supervised pretraining on a large and visually diverse corpus
gives DINOv2 ViT-L general-purpose features that capture broad image statistics
such as texture, color and scene layout. Natural images therefore occupy a
clearly different region of its feature space than histology does. UNI2-h,
pretrained only on histopathology, encodes tissue morphology and has little
reason to represent natural images in a structured way. CNN-Seg's ResNet34,
fine-tuned end to end for tumor segmentation, largely compresses its inputs onto
the features needed for that task, so many natural images are mapped close to
the histology patches.

\end{document}